\documentclass[conference]{IEEEtran}
\IEEEoverridecommandlockouts

\newif\ifanonymous
\newif\ifarxiv
\newif\ifaccepted
\anonymousfalse
\arxivtrue
\acceptedfalse
\newcommand*{\paperdoi}{}

\usepackage[T1]{fontenc}
\usepackage{amsmath, amssymb}
\usepackage{cite}
\usepackage{graphicx}
\usepackage{booktabs}
\usepackage{siunitx}
\usepackage[hidelinks]{hyperref}
\ifanonymous\else
  \hypersetup{pdftitle={Overtaking at Highway Speed: A Maneuver-Aware Decision Layer for Autoware},
    pdfauthor={Marvin Seegert, Lukas L\"udemann, Korbinian Moller, Johannes Betz}}
\fi
\usepackage{glossaries}
\glsdisablehyper 
\usepackage{microtype}
\usepackage{tikz}
\usepackage{pgfplots}
\pgfplotsset{compat=1.18}
\usepgfplotslibrary{groupplots}
\usepackage{makecell}
\usepackage{multirow}
\usetikzlibrary{arrows.meta,positioning,backgrounds, calc}

\ifarxiv
  \ifaccepted
    \newcommand{\arxivnotice}{\copyright~2027 IEEE. Personal use of this material is permitted. Permission from IEEE must be obtained for all other uses, in any current or future media, including reprinting/republishing this material for advertising or promotional purposes, creating new collective works, for resale or redistribution to servers or lists, or reuse of any copyrighted component of this work in other works.%
      \ifx\paperdoi\empty\else\ DOI: \href{https://doi.org/\paperdoi}{\paperdoi}\fi}
  \else
    \newcommand{\arxivnotice}{This work has been submitted to the IEEE for possible publication. Copyright may be transferred without notice, after which this version may no longer be accessible.}
  \fi
  \usepackage{eso-pic}
  \AddToShipoutPictureFG*{\AtPageUpperLeft{\raisebox{-\height}{%
    \parbox[t]{\paperwidth}{\vspace*{14pt}\centering
    \parbox{\textwidth}{\centering\footnotesize \arxivnotice}}}}}
\fi

\graphicspath{{figures/}}
\newacronym{av}{AV}{Autonomous Vehicle}%
\newacronym{ad}{AD}{Autonomous Driving}%
\newacronym{ads}{ADS}{Autonomous Driving System}%
\newacronym{aw}{AW}{Autoware}%
\newacronym{adas}{ADAS}{Advanced Driver Assistance System}%
\newacronym{ros2}{ROS~2}{Robot Operating System 2}%
\newacronym{sd}{SD}{Safety Driver}
\newacronym{fsm}{FSM}{Finite State Machine}
\newacronym{mpc}{MPC}{Model Predictive Controller}
\newacronym{mdp}{MDP}{Markov Decision Process}
\newacronym{mobil}{MOBIL}{Minimizing Overall Braking Induced by Lane Changes}
\newacronym{idm}{IDM}{Intelligent Driver Model}
\newacronym{mobilp}{MOBIL+}{maneuver-aware extension of MOBIL}
\newacronym{odd}{ODD}{Operational Design Domain}

\newacronym{de}{disengagement}{disengagement}
\newacronym{cadmv}{CA DMV}{California Department of Motor Vehicles}
\newacronym{tod}{ToD}{Teleoperated Driving}
\newacronym{ttc}{TTC}{Time to Collision}
\newacronym{pet}{PET}{Post Encroachment Time}
\newacronym{cfd}{CFD}{Constant Fraction Discriminator}
\newacronym{tdoa}{TDOA}{Time Difference of Arrival}
\newacronym{dbscan}{DBSCAN}{Density-Based Spatial Clustering of Applications with Noise}
\newacronym{ransac}{RANSAC}{Random Sample Consensus}
\newacronym{roi}{ROI}{Region of Interest}
\newacronym{crlb}{CRLB}{Cram\'er--Rao Lower Bound}
\newacronym{rms}{RMS}{Root Mean Square}
\newacronym{ci}{CI}{Confidence Interval}
\newacronym{los}{LOS}{Line-of-Sight}
\newacronym{nlos}{NLOS}{Non-Line-of-Sight}
\newacronym{cad}{CAD}{Computer-Aided Design}
\newacronym{snr}{SNR}{Signal-to-Noise Ratio}
\newacronym{lidar}{LiDAR}{Light Detection and Ranging}
\newacronym{gcc}{GCC}{Generalized Cross-Correlation}
\newacronym{vrtf}{VRTF}{Vehicle-Related Transfer Function}
\newacronym{ptp}{PTP}{Precision Time Protocol}
\newacronym{slam}{SLAM}{Simultaneous Localization and Mapping}

\title{\LARGE \bf Overtaking at Highway Speed:\\ A Maneuver-Aware Decision Layer for Autoware}

\ifanonymous
    \author{Anonymous Author(s)}
\else
    \author{Marvin Seegert, Lukas L\"udemann, Korbinian Moller, and Johannes Betz%
    \thanks{M. Seegert, L. L\"udemann, K. Moller and J. Betz are with the Professorship of Autonomous Vehicle Systems, TUM School of Engineering and Design, Technical University of Munich, 85748 Garching, Germany, and with the Munich Institute of Robotics and Machine Intelligence (MIRMI).}%
    }
\fi

\begin{document}
\bstctlcite{IEEEauthorlist:BSTcontrol}
\maketitle

\begin{abstract}
Overtaking on a multi-lane highway requires an autonomous vehicle to decide when to leave its lane, whether to continue the maneuver as its speed advantage shrinks, and when to return to its own lane. Existing decision-making strategies have been evaluated primarily in simulation, at low speeds, or using custom-designed planners. Utility-based models such as \acrfull{mobil} evaluate each lane change individually without considering the ongoing maneuver sequence, while state machine strategies prescribe a fixed sequence of maneuver phases. We present the open-source Highway Overtaking Module that extends Autoware with this decision-making level and leaves path generation and safety checks to the native planner. Its policy, \acrshort{mobilp}, extends \acrshort{mobil} with a speed-deficit gate, target tracking, handover to successive targets, and a passing timeout. In 174 simulation runs across 42 configurations, \acrshort{mobilp} ensures continuous overtaking maneuvers similar to a headway-based \acrfull{fsm}, overtakes across multiple lanes, and needs 21\% less time than \acrshort{mobil} to complete the maneuver when the target vehicle temporarily accelerates. A recorded drive on a public highway shows a fully autonomous overtaking maneuver of a truck by accelerating from \SI{84}{\kilo\meter/\hour} to over \SI{100}{\kilo\meter/\hour} without safety-driver intervention.

\noindent The code is available at:
\ifanonymous\url{https://anonymous.4open.science/r/highway-overtaking-module-0655/}%
\else\\\href{https://github.com/TUM-AVS/TUM-Autoware-Highway-Overtaking}{github.com/TUM-AVS/TUM-Autoware-Highway-Overtaking}\fi.
\end{abstract}

\section{Introduction}
\label{sec:introduction}

Overtaking a slower vehicle on a multi-lane highway is one of the most difficult tactical decisions an \acrfull{av} must make. The vehicle changes to the adjacent lane, overtakes the slower vehicle, and returns to its original lane, all at speeds where gaps open and close regularly. Beyond planning each lane change, the autonomous driving system must decide whether to initiate the maneuver, whether to continue passing as the speed advantage diminishes, and when to return, all while maintaining its overall route.

Two classes of knowledge-based decision-making strategies dominate. Utility-based models such as \acrfull{mobil}~\cite{kesting2007} evaluate each lane change individually and do not take into account the maneuver currently being performed. Therefore, a temporary loss of speed advantage can cause them to abort an overtaking maneuver prematurely. \acrfull{fsm} designs encode the maneuver as a fixed sequence of phases~\cite{kakade2018}, so that capabilities such as overtaking across multiple lanes or aborting a stalled overtaking maneuver must be added as additional states~\cite{Palatti.2021}. Learning-based strategies increase the training effort and reduce transparency~\cite{Hu.2025}. This paper investigates how decisions at the maneuver level interact with the execution constraints of a complete \acrshort{av} software stack.

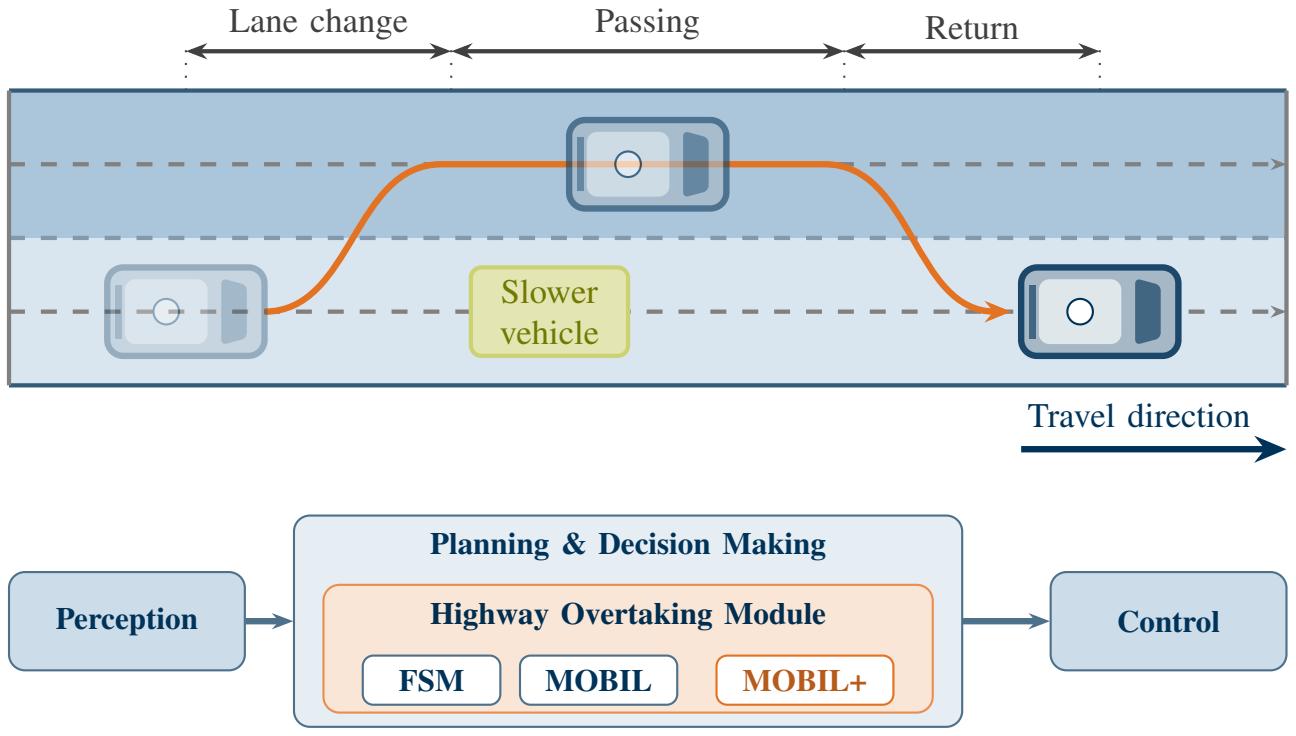
\begin{figure}[t]

\definecolor{TUMBlue1}{HTML}{003359}
\definecolor{TUMBlue2}{HTML}{005293}
\definecolor{TUMGreen}{HTML}{A2AD00}
\definecolor{TUMOrange}{HTML}{E37222}

\providecommand{\edgarcar}[3]{
  \begin{scope}[shift={(#1,#2)}, transparency group, opacity=#3]
    \fill[TUMBlue1!35, rounded corners=3pt] (-0.8,-0.45) rectangle (0.8,0.45);
    \fill[TUMBlue1!12, rounded corners=2pt] (-0.62,-0.33) rectangle (0.22,0.33);
    \fill[TUMBlue1!75, rounded corners=1pt] (0.36,-0.34) -- (0.62,-0.27) -- (0.62,0.27) -- (0.36,0.34) -- cycle;
    \fill[TUMBlue1!75] (-0.72,-0.27) rectangle (-0.65,0.27);
    \filldraw[fill=white, draw=TUMBlue1, line width=0.4pt] (-0.2,0) circle (0.13);
    \draw[TUMBlue1!90, very thick, rounded corners=3pt] (-0.8,-0.45) rectangle (0.8,0.45);
  \end{scope}}

\begin{tikzpicture}[
  scale=0.65,
  transform shape,
  centerline/.style={dashed, gray, thick, -{Stealth[length=3pt]}},
  annotation/.style={font=\normalsize},
  dim/.style={{Stealth[length=4pt, width=3pt]}-{Stealth[length=4pt, width=3pt]}, thick, gray!50!black},
  box/.style={draw=TUMBlue1!70, fill=TUMBlue2!20, rounded corners=3pt, minimum height=1.0cm,
              font=\small\bfseries, text=TUMBlue1},
  chip/.style={draw=TUMBlue1!70, fill=white, rounded corners=2pt, minimum height=0.5cm,
               font=\small\bfseries, text=TUMBlue1, inner sep=2pt},
]

\begin{scope}[on background layer]
  \fill[TUMBlue2!33] (0.5, 1.5) rectangle (13.5, 3.0);
  \fill[TUMBlue2!15] (0.5, 0.0) rectangle (13.5, 1.5);
\end{scope}
\draw[thick, TUMBlue1!80] (0.5, 3.0) -- (13.5, 3.0);
\draw[thick, TUMBlue1!80] (0.5, 0.0) -- (13.5, 0.0);
\draw[thick, TUMBlue1!50, dashed] (0.5, 1.5) -- (13.5, 1.5);
\draw[thick, gray] (0.5, 0.0) -- (0.5, 3.0);
\draw[thick, gray] (13.5, 0.0) -- (13.5, 3.0);
\draw[centerline] (0.5, 2.25) -- (13.5, 2.25);
\draw[centerline] (0.5, 0.75) -- (13.5, 0.75);

\draw[TUMOrange, very thick, -{Stealth[length=5pt, width=4pt]}]
  (3.1,0.75) .. controls (4.0,0.75) and (4.0,2.25) .. (4.9,2.25)
  -- (8.8,2.25) .. controls (9.7,2.25) and (9.7,0.75) .. (10.7,0.75);

\fill[TUMGreen!30, rounded corners=2pt] (5.2, 0.3) rectangle (6.8, 1.2);
\draw[TUMGreen!55, thick, rounded corners=2pt] (5.2, 0.3) rectangle (6.8, 1.2);
\node[annotation, text=TUMGreen!70!black, anchor=north, align=center] at (6.0, 1.2) {Slower\\vehicle};

\edgarcar{2.3}{0.75}{0.35}
\edgarcar{7.0}{2.25}{0.65}
\edgarcar{11.6}{0.75}{1.0}

\foreach \x in {2.3,5.0,9.0,11.6}{\draw[gray!60!black, thin, dotted] (\x, 3.0) -- (\x, 3.5);}
\draw[dim] (2.3, 3.4) -- (5.0, 3.4);
\draw[dim] (5.0, 3.4) -- (9.0, 3.4);
\draw[dim] (9.0, 3.4) -- (11.6, 3.4);
\node[annotation, text=gray!50!black, above] at (3.65, 3.4) {Lane change};
\node[annotation, text=gray!50!black, above] at (7.0, 3.4) {Passing};
\node[annotation, text=gray!50!black, above] at (10.3, 3.4) {Return};

\draw[-{Stealth[length=6pt, width=5pt]}, TUMBlue1, very thick] (10.8, -0.65) -- (13.5, -0.65);
\node[annotation, text=TUMBlue1, anchor=south] at (12, -0.55) {Travel direction};

\node[box, minimum width=2.4cm] (per) at (1.7,-2.4) {Perception};
\node[box, minimum width=2.4cm] (ctl) at (12.3,-2.4) {Control};
\node[draw=TUMBlue1!70, fill=TUMBlue2!10, rounded corners=3pt, minimum width=6.8cm, minimum height=2.15cm] (plan) at (6.8,-2.4) {};
\node[anchor=north, annotation, font=\small\bfseries, text=TUMBlue1] at ($(plan.north)+(0,-0.06)$) {Planning \& Decision Making};
\node[draw=TUMOrange!80, fill=TUMOrange!18, rounded corners=3pt, minimum width=6.2cm, minimum height=1.3cm] (mod) at (6.8,-2.68) {};
\node[anchor=north, annotation, font=\small\bfseries, text=TUMBlue1!90!black] at ($(mod.north)+(0,-0.06)$) {Highway Overtaking Module};
\node[chip, minimum width=1.4cm] at (4.8,-3) {FSM};
\node[chip, minimum width=1.6cm] at (6.5,-3) {MOBIL};
\node[chip, minimum width=1.8cm, draw=TUMOrange, text=TUMOrange!80!black] at (8.6, -3) {MOBIL+};
\draw[-{Stealth[length=4pt, width=3pt]}, very thick, TUMBlue1!70] (per.east) -- (plan.west);
\draw[-{Stealth[length=4pt, width=3pt]}, very thick, TUMBlue1!70] (plan.east) -- (ctl.west);

\end{tikzpicture}
    \caption{Highway overtaking with the proposed module. The \emph{Highway Overtaking Module} decides when to change lanes, pass, and return using one of three policies. Autoware's native planning and control execute the requested lane changes.}
    \label{fig:title_graphic}
\end{figure}
\vspace{1.2em}

Modular open-source stacks such as Autoware~\cite{kato2018autoware} make it possible to study this interaction using a real vehicle. Autoware plans and verifies lane-change paths, but only changes lanes when the route requires it, and does not provide a decision layer for discretionary overtaking~\cite{autowarelc}. In this paper, we add this layer as the \emph{Highway Overtaking Module} (Fig.~\ref{fig:title_graphic}), keeping Autoware’s path generation and safety checks unchanged and using them to compare three decision policies under a single planner. Our maneuver-aware policy \acrshort{mobilp} extends \acrshort{mobil} with a speed-deficit gate, target tracking with handover, and a passing timeout. We find that this persistence keeps overtaking maneuvers continuous where \acrshort{mobil} returns prematurely, whereas the delayed recovery succeeds only if the planner can still execute the return. We make the following contributions:
\begin{itemize}
    \item An open-source \emph{Highway Overtaking Module} that connects route-aware tactical decisions to Autoware's native planning and execution while retaining its downstream path generation and safety checks.
    \item \acrshort{mobilp}, a maneuver-aware extension of \acrshort{mobil} that tracks the overtaken vehicle across successive targets and requests a return when passing stalls.
    \item A scenario-based comparison with adapted \acrshort{fsm} and \acrshort{mobil} baselines, which shows that maneuver persistence and timely recovery trade off through the executability of the return.
    \item A recorded autonomous overtaking maneuver on a public highway, reaching speeds above \SI{100}{\kilo\meter/\hour}.
\end{itemize}

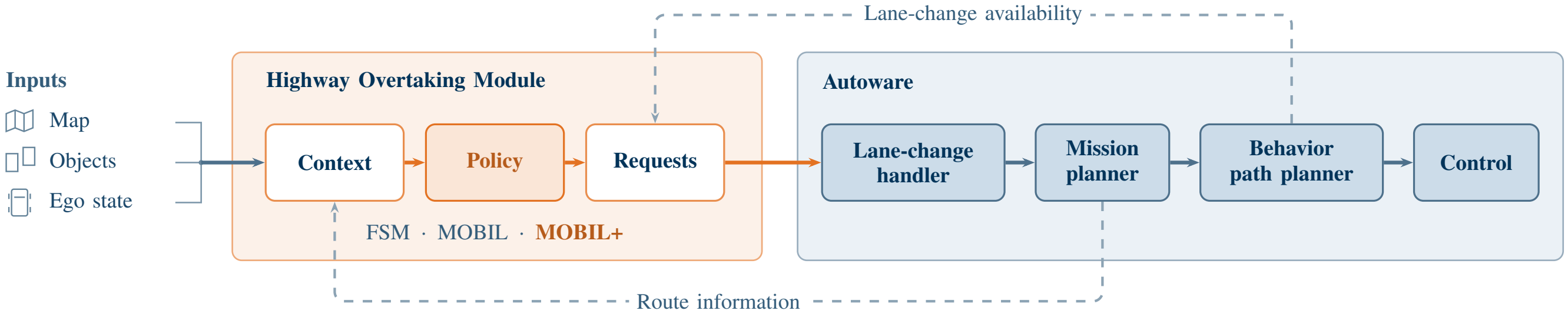
\begin{figure*}[t]
    \centering
\begingroup
\definecolor{TUMBlue1}{HTML}{003359}
\definecolor{TUMBlue2}{HTML}{005293}
\definecolor{TUMOrange}{HTML}{E37222}
\begin{tikzpicture}[
  x=1cm,y=1cm,
  font=\scriptsize,
  block/.style={draw=TUMBlue1!70,fill=TUMBlue2!20,line width=0.6pt,
    minimum height=0.86cm,inner xsep=5pt,inner ysep=3pt,
    rounded corners=3pt,align=center,text=TUMBlue1,font=\scriptsize\bfseries},
  own/.style={block,draw=TUMOrange!80,fill=white},
  flow/.style={-{Stealth[length=4pt,width=3pt]},very thick,draw=TUMBlue1!70},
  feedback/.style={-{Stealth[length=3.5pt,width=2.6pt]},thick,dashed,
    draw=TUMBlue1!45,rounded corners=3pt},
  label/.style={font=\scriptsize,text=TUMBlue1!80},
  heading/.style={anchor=west,inner sep=0pt,font=\scriptsize\bfseries},
]
  \filldraw[fill=TUMOrange!10,draw=TUMOrange!60,line width=0.5pt,rounded corners=3pt]
    (2.7,-1.10) rectangle (8.65,1.24);
  \filldraw[fill=TUMBlue2!8,draw=TUMBlue1!40,line width=0.5pt,rounded corners=3pt]
    (9.05,-1.10) rectangle (17.65,1.24);
  \node[heading,text=TUMBlue1!80] at (0.15,0.91) {Inputs};
  \node[heading,text=TUMBlue1] at (3.075,0.91) {Highway Overtaking Module};
  \node[heading,text=TUMBlue1] at (9.325,0.91) {Autoware};

  \node[own,minimum width=1.55cm] (context) at (3.85,0) {Context};
  \node[own,minimum width=1.55cm,fill=TUMOrange!18,draw=TUMOrange,
    text=TUMOrange!80!black] (policy) at (5.65,0) {Policy};
  \node[own,minimum width=1.55cm] (request) at (7.45,0) {Requests};
  \node[block,minimum width=2.05cm,inner xsep=4pt] (handler) at (10.35,0)
    {Lane-change\\handler};
  \node[block,minimum width=1.50cm,inner xsep=4pt] (mission) at (12.475,0)
    {Mission\\planner};
  \node[block,minimum width=2.05cm,inner xsep=4pt] (planner) at (14.60,0)
    {Behavior\\path planner};
  \node[block,minimum width=1.40cm,inner xsep=4pt] (control) at (16.675,0)
    {Control};

  \draw[flow,draw=TUMOrange] (context) -- (policy);
  \draw[flow,draw=TUMOrange] (policy) -- (request);
  \draw[flow,draw=TUMOrange] (request) -- (handler);
  \draw[flow] (handler) -- (mission);
  \draw[flow] (mission) -- (planner);
  \draw[flow] (planner) -- (control);
  \node[label] at (5.65,-0.78)
    {FSM\enspace\textperiodcentered\enspace MOBIL\enspace\textperiodcentered\enspace
      {\color{TUMOrange!80!black}\bfseries MOBIL+}};

  \begin{scope}[shift={(0.31,0.45)},draw=TUMBlue1!60,line width=0.45pt]
    \draw (-0.15,-0.10) -- (-0.15,0.10) -- (-0.05,0.14)
      -- (0.05,0.10) -- (0.15,0.14) -- (0.15,-0.06)
      -- (0.05,-0.10) -- (-0.05,-0.06) -- cycle;
    \draw (-0.05,-0.06) -- (-0.05,0.14);
    \draw (0.05,-0.10) -- (0.05,0.10);
  \end{scope}
  \begin{scope}[shift={(0.31,0)},draw=TUMBlue1!60,line width=0.45pt]
    \draw (-0.15,-0.10) rectangle (-0.02,0.10);
    \draw (0.04,-0.03) rectangle (0.17,0.17);
  \end{scope}
  \begin{scope}[shift={(0.31,-0.45)},draw=TUMBlue1!60,line width=0.45pt]
    \draw[rounded corners=0.7pt] (-0.09,-0.15) rectangle (0.09,0.15);
    \draw (-0.06,0.06) -- (0.06,0.06);
    \draw (-0.12,0.10) -- (-0.12,0.04);
    \draw (0.12,0.10) -- (0.12,0.04);
    \draw (-0.12,-0.05) -- (-0.12,-0.11);
    \draw (0.12,-0.05) -- (0.12,-0.11);
  \end{scope}
  \node[anchor=west,inner sep=0pt,text=TUMBlue1!90] at (0.64,0.45) {Map};
  \node[anchor=west,inner sep=0pt,text=TUMBlue1!90] at (0.64,0) {Objects};
  \node[anchor=west,inner sep=0pt,text=TUMBlue1!90] at (0.64,-0.45) {Ego state};
  \draw[draw=TUMBlue1!50,line width=0.5pt] (2.06,0.45) -- (2.35,0.45)
    -- (2.35,-0.45) -- (2.06,-0.45);
  \draw[draw=TUMBlue1!50,line width=0.5pt] (2.06,0) -- (2.35,0);
  \fill[TUMBlue1!60] (2.35,0) circle (0.8pt);
  \draw[flow] (2.35,0) -- (context.west);

  \draw[feedback] (planner.north) -- (14.60,1.66)
    -- node[label,fill=white,inner sep=2.5pt] {Lane-change availability} (7.45,1.66)
    -- (request.north);
  \draw[feedback] (mission.south) -- (12.475,-1.56)
    -- node[label,fill=white,inner sep=2.5pt] {Route information} (3.85,-1.56)
    -- (context.south);
\end{tikzpicture}
\endgroup
    \caption{Architecture of the \emph{Highway Overtaking Module} together with the Autoware environment.
    The module forms lane and traffic context, evaluates the selected policy, and
    issues and supervises lane-change requests. Updated route preferences convey
    tactical intent to Autoware's native planning and control.
    Dashed arrows indicate route information and lane-change availability fed back to the module.}
    \label{fig:highway_overtaking_architecture}
\end{figure*}

\section{Related Work}
\label{sec:related}
Deciding whether and when to overtake is part of tactical behavior planning, which requires rapidity, consistency, providentness, and determinism~\cite{Ulbrich.2015}. Nilsson et al.~\cite{nilsson2016} divide a lane change into three steps: deciding whether it is desirable, selecting the gap and the timing, and planning the trajectory. Our module decides whether to initiate, continue, or abort an overtaking maneuver, while existing software stacks handle the safety checks, trajectory generation, and execution of each lane change. Approaches to such decisions can be broadly divided into knowledge-based methods, such as state machines and utility functions, and learning-based methods~\cite{nilsson2016, Hu.2025, Alizadeh.2019}.

Among knowledge-based methods, \acrshort{fsm}s divide overtaking into explicit phases. Kakade~\cite{kakade2018}, whose \acrshort{fsm} we adapt as a baseline, triggers these phases by headway thresholds. Palatti~\cite{Palatti.2020} couples an \acrshort{fsm} with a nonlinear \acrfull{mpc} for simulated low-speed passing maneuvers on roads with one lane per direction of travel, and Palatti et al.~\cite{Palatti.2021} later add an abort state. Jeon et al.~\cite{jeon2022} use a conditional state machine with lane-changing, overtaking, and returning states, including a return from unsafe lane changes, to set the constraints of a chance-constrained \acrshort{mpc} in simulated highway traffic. Chae and Yi~\cite{Chae.2020} combine a driving mode decision with probabilistic prediction and stochastic \acrshort{mpc} and demonstrate overtaking on a public expressway, including passing four vehicles before returning to the original lane.

Utility-based methods evaluate the benefit of candidate lane changes. \acrshort{mobil}~\cite{kesting2007}, our second baseline, weighs the acceleration gain of the ego vehicle against the acceleration changes of the affected following vehicles using a politeness factor. It has few intuitive parameters and extends to multiple lanes, but has no notion of an ongoing overtaking maneuver. Ardelt et al.~\cite{Ardelt.2012} separate probabilistic lane-change requests from feasibility checks and report 32 lane changes without intervention on a \SI{65}{\kilo\meter} freeway drive in real traffic. {\c{C}}ald{\i}ran et al.~\cite{Caldiran.2021} combine probabilistic lane utilities with deterministic gap selection and test this approach on a highway. In simulation, Huang et al.~\cite{Huang.2022} optimize the change into the overtaking lane for efficiency and base the return on safety.

Other knowledge-based methods, such as fuzzy control~\cite{Naranjo.2008}, variants of the \acrlong{mdp}~\cite{Sezer.2018, Wang.2025}, and game theory~\cite{Smirnov.2021}, mainly address overtaking on two-lane roads or urban lane changes and are evaluated in simulation or on real vehicles at up to \SI{55}{\kilo\meter/\hour}.

In contrast, learning-based methods such as imitation and reinforcement learning derive strategies from demonstrations or interactive experiences, which can require a significant amount of training and often makes the resulting decision-making logic less transparent~\cite{Hu.2025}. Hoel et al.~\cite{Hoel.2020} combine Monte Carlo tree search with deep reinforcement learning and outperform a \acrshort{mobil}-based baseline in the evaluated highway and exit scenarios. Zhang et al.~\cite{Zhang.2026} use hierarchical reinforcement learning to avoid overtaking traps, and Shamsoshoara et al.~\cite{Shamsoshoara.2024} employ imitation learning to control an existing Travel Assist controller. All three approaches are evaluated in simulation only.

Closest to our work are overtaking policies within Autoware. Malayjerdi et al.~\cite{Malayjerdi.2026} use a reinforcement learning agent to choose between following, overtaking, and aborting by switching the parameter sets of OpenPlanner, a planner integrated into Autoware.AI in place of its planning modules. They validate this on a real shuttle, though only for overtaking a single vehicle on a two-lane road with oncoming traffic at vehicle speeds below \SI{11}{\kilo\meter/\hour}. Zang et al.~\cite{Zang.2022} implement rule-based overtaking for simulated races with Autoware.Auto, but replace its global and behavioral planners, which are designed for low speeds, with user-defined nodes.
To the best of our knowledge, no previous work has provided a decision-making layer for discretionary lane changes on multi-lane highways in the Autoware Universe that preserves its native planning and execution. We fill this gap with a module whose policy, \acrshort{mobilp}, preserves the utility-based evaluation of individual lane changes but adds the maneuver context. It tracks the overtaken vehicle across successive targets and requests a return to the original lane if an overtaking maneuver stalls. In contrast to previous work with Autoware, we demonstrate overtaking on a public highway, reaching speeds above \SI{100}{\kilo\meter/\hour}.

\section{Highway Overtaking Module}
\label{sec:module}

\subsection{Task and Decision Boundary}
This study focuses on the discretionary overtaking of slower vehicles compared to the ego vehicle on multi-lane highways. The global route, including the planned highway exit, is predetermined and may not be changed. The objective is to initiate and coordinate an overtaking maneuver and then return to the original lane while adhering to this route. Mandatory lane changes to stay on the route, as well as overtaking into oncoming traffic, are outside the scope of the decision layer.

With each decision update, the policy may request a lane change to the left or to the right, or it may issue no new request. In the latter case, the current lane preference remains in effect, allowing for following, waiting, and continued passing. Lane-change requests express tactical intentions, while their execution depends on downstream planning modules, so the requested and observed maneuver sequences may differ.

\subsection{Integration and Division of Responsibility}
Figure~\ref{fig:highway_overtaking_architecture} shows the architecture used for the decision policies under test. The module combines the ego state, perceived objects, and the Lanelet2 map and route~\cite{poggenhans2018} into a lane-relative traffic representation. The current and neighboring lane sequences, as well as the nearest vehicles ahead and behind, form the context for evaluating the policies.

The tactical intent is implemented by changing the preferred lanelets within the existing route. Autoware's manual lane-change handler forwards the request to the mission planner, which updates these preferences while retaining the destination and the route's identity. This approach combines discretionary overtaking with Autoware's native route-following behavior. The behavior path planner generates and checks the corresponding lane-change path~\cite{autowarelc}, after which downstream motion planning and control take place.

New requests wait until Autoware reports that new lane-change requests are permitted. The decision layer registers a lane change when the route lanelet closest to the vehicle belongs to the requested target-lane sequence. This observed change advances the maneuver state. Requests and updates to the policy state originate from the decision layer, while the resulting speed, braking, and lane-change trajectories reflect the interaction between the decision layer and the downstream planning and control systems.

\subsection{Operational Constraints and Recovery}
The intended operational design domain is autonomous driving on highways, where overtaking on the right is not allowed. New decisions require autonomous control and a road that qualifies as a highway, which can be provided either explicitly through map data or implicitly through speed limits and map geometry (number of lanes, sufficient distance from intersections, crosswalks, and traffic lights). A request to change to the left lane also requires that there is an available lane to the left.

The route constrains both the initiation and extension of a pass. Let $d_{\mathrm{avail}}$ denote the remaining length of the candidate left lane along the current route. A left request is eligible only if $d_{\mathrm{avail}} \geq d_{\mathrm{min}}$, with
\begin{equation}
d_{\mathrm{min}} = d_{\mathrm{default}} \left(1 + c_{\mathrm{lc}} \cdot b_{\mathrm{risk}}\right).
\label{eq:min_dist}
\end{equation}
Here, $d_{\mathrm{default}}$ is the initial distance threshold, and $b_{\mathrm{risk}}$ scales the additional distance margin. The lane-change counter $c_{\mathrm{lc}}$ starts at zero, increases by one after each observed lane change to the left, and decreases by one after each lane change to the right. The resulting threshold requires a longer remaining route length as additional return transitions become necessary. Equation~\eqref{eq:min_dist} is a heuristic based on route geometry and maneuver history and applies to all policies.

A requested lane change may remain unexecuted and be discarded, for example, because no suitable gap becomes available. If the target lane is not reached within the configured request timeout, the module requests restoration of the original lane preferences. Since the timeout can also expire while a lane change is being executed, this request waits until the planner permits route changes, so that no lane change under execution is interrupted. Rejected or unacknowledged restoration requests are retried. The lane-change counter and target context are retained until ego physically reaches the original lane and the planner releases execution. A cooldown then precedes new decisions. All policies share this request-recovery mechanism. The passing timeout in Section~\ref{sec:policies} addresses an ongoing pass that has stalled.

\section{Decision Policies}
\label{sec:policies}
We compare two baselines, a headway-based \acrshort{fsm} and \acrshort{mobil}, with the proposed extension \acrshort{mobilp}. Both baselines are taken from the literature and adapted only where required for executable requests, mainly by temporal filtering and the shared route and recovery mechanisms of Section~\ref{sec:module} (Table~\ref{tab:extensions}). \acrshort{mobilp} builds on the adapted \acrshort{mobil} baseline, so that differences between the two come from its additional mechanisms.
\begin{table}[t]
\centering
\caption{Shared module and policy mechanisms.}
\label{tab:extensions}
\footnotesize
\setlength{\tabcolsep}{3pt}
\begin{tabular}{@{}lccc@{}}
\toprule
Mechanism & \acrshort{fsm} & \acrshort{mobil} & \acrshort{mobilp} \\
\midrule
\multicolumn{4}{@{}l}{\textit{Shared module}} \\
Domain and route constraints & \checkmark & \checkmark & \checkmark \\
Lane-change counter & \checkmark & \checkmark & \checkmark \\
Request timeout and recovery & \checkmark & \checkmark & \checkmark \\
\midrule
\multicolumn{4}{@{}l}{\textit{Decision policy}} \\
Temporal filtering & \checkmark & \checkmark & \checkmark \\
Successive left lane changes & -- & \checkmark & \checkmark \\
Ego speed-deficit gate & -- & -- & \checkmark \\
Target tracking and handover & -- & -- & \checkmark \\
Stalled-pass return request & -- & -- & \checkmark \\
\bottomrule
\end{tabular}
\end{table}

\subsection{Headway-Based FSM}
The baseline follows the six phases of Kakade's \acrshort{fsm}~\cite{kakade2018}, namely normal driving, approach, following, lane change to the left, passing, and return. The distance to the vehicle ahead and the time headway $h=\Delta s/v_{\mathrm{ego}}$, with longitudinal distance $\Delta s$ and ego speed $v_{\mathrm{ego}}$, trigger the approach and passing phases, and the headway to the follower in the adjacent lane restricts the left change and the return.

\emph{Adaptations:} State dwell times suppress rapid transitions, and a minimum dwell time in the passing phase prevents an immediate return. The published transition graph is kept. It allows neither a further lane change to the left during passing nor a return from a stalled pass.

\subsection{MOBIL}
The second baseline implements the asymmetric \acrshort{mobil} incentive criterion~\cite{kesting2007} and uses the \acrfull{idm}~\cite{treiber2000} to estimate the longitudinal accelerations before ($a$) and after ($\tilde{a}$) a lane change. A lane change to the left (L) or right (R) is admissible if
\begin{subequations}
\label{eq:mobil}
\begin{align}
& \tilde{a}_n \geq -b_{\mathrm{safe}} \text{ for L}, \quad \tilde{a}_o \geq -b_{\mathrm{safe}} \text{ for R}, \label{eq:mobil_safety}\\
\mathrm{L}\colon\; & \tilde{a}_c - a_c^{\mathrm{asym}} + p\,(\tilde{a}_n - a_n) > \Delta a_{\mathrm{th}} + \Delta a_{\mathrm{bias}}, \label{eq:mobil_left}\\
\mathrm{R}\colon\; & \tilde{a}_c^{\mathrm{asym}} - a_c + p\,(\tilde{a}_o - a_o) > \Delta a_{\mathrm{th}} - \Delta a_{\mathrm{bias}}. \label{eq:mobil_right}
\end{align}
\end{subequations}
Here, $c$ denotes the ego vehicle, and $o$ and $n$ its followers on the current and target lane. The politeness factor $p$ weights the follower's change in acceleration, and the combined gain must exceed the threshold $\Delta a_{\mathrm{th}}$. A directional bias $\Delta a_{\mathrm{bias}}$ favors returning to the right lane, while the braking threshold~$b_{\mathrm{safe}}$ limits the predicted deceleration of the follower in the politeness term. The label $\mathrm{asym}$ denotes an acceleration estimate adjusted for asymmetric passing rules to discourage overtaking on the right~\cite{kesting2007}.

\emph{Adaptations:} The \acrshort{idm} desired speed of other vehicles is assigned per vehicle class, a request is issued only after Eq.~\eqref{eq:mobil} has held for consecutive approval cycles, left requests require a vehicle ahead and sufficient remaining route length according to Eq.~\eqref{eq:min_dist}, and right requests require \mbox{$c_{\mathrm{lc}}>0$}. The incentive itself is unchanged and depends neither on the identity of the overtaken vehicle nor on the duration of the maneuver.

\subsection{Maneuver-Aware MOBIL Extension}
\acrshort{mobilp} retains the \acrshort{mobil} evaluation and adds information about the current passing maneuver. A left request additionally requires the ego speed to be below its speed limit by a configurable margin, so that a pass is only started when ego can gain speed. With the left request, the current lead vehicle and its lane sequence are registered as the overtaking target, and its identity is tracked across observations. A second left request thus re-targets the lead vehicle in the first passing lane, and a completed return clears the target.

\emph{Return condition:} Let $\Delta s_T$ be the signed longitudinal distance of the tracked target from ego, positive when ahead. After a minimum holding period in the left lane, a return requires the filtered \acrshort{mobil} criterion and $\Delta s_T < -d_{\mathrm{pass}}$, which prevents cutting in closely ahead of the target. Loss of the target or its departure from the stored lane sequence lifts this constraint.

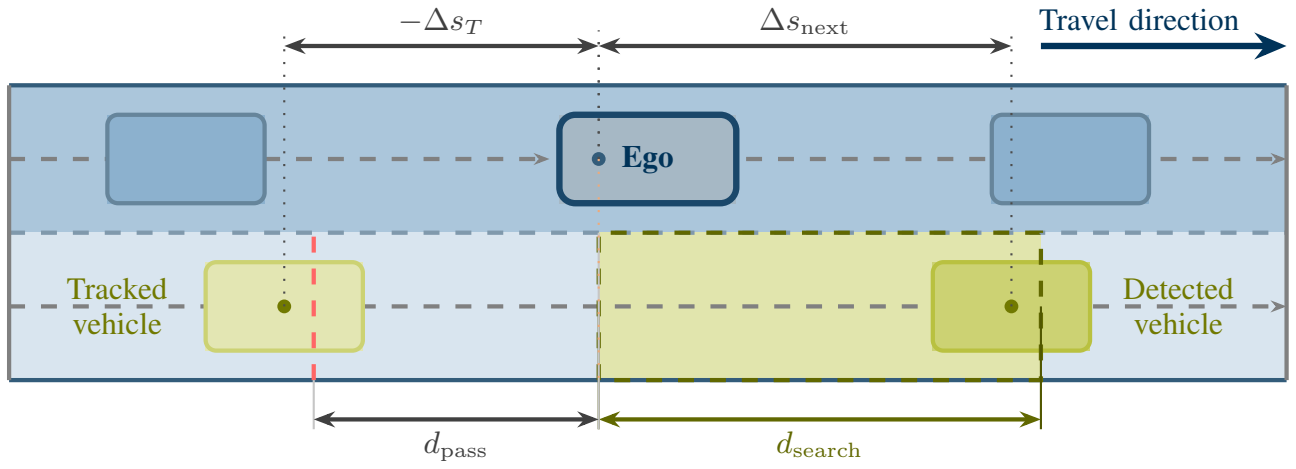
\begin{figure}[t]
    \centering
\definecolor{TUMBlue1}{HTML}{003359}    
\definecolor{TUMBlue2}{HTML}{005293}    
\definecolor{TUMGreen}{HTML}{A2AD00}    
\definecolor{TUMOrange}{HTML}{E37222}   

\begin{tikzpicture}[
  scale=0.65,
  transform shape,
  centerline/.style={dashed, gray, thick, -{Stealth[length=3pt]}},
  annotation/.style={font=\small},
  ego route/.style={
    TUMBlue1!70, very thick, -{Stealth[length=5pt, width=4pt]},
  },
  dim/.style={
    {Stealth[length=4pt, width=3pt]}-{Stealth[length=4pt, width=3pt]},
    thick, gray!50!black,
  },
]


\begin{scope}[on background layer]
  \fill[TUMBlue2!33] (0.5, 1.5) rectangle (13.5, 3.0);
  \fill[TUMBlue2!15] (0.5, 0.0) rectangle (13.5, 1.5);
\end{scope}

\fill[TUMGreen!32] (6.5, 0.0) rectangle (11, 1.5);

\draw[thick, TUMBlue1!80] (0.5, 3.0) -- (13.5, 3.0);
\draw[thick, TUMBlue1!80] (0.5, 0.0) -- (13.5, 0.0);
\draw[thick, TUMBlue1!50, dashed] (0.5, 1.5) -- (13.5, 1.5);
\draw[thick, gray] (0.5, 0.0) -- (0.5, 3.0);
\draw[thick, gray] (13.5, 0.0) -- (13.5, 3.0);

\draw[centerline] (0.5, 2.25) -- (6.0, 2.25);
\draw[centerline] (8.0, 2.25) -- (13.5, 2.25);
\draw[centerline] (0.5, 0.75) -- (13.5, 0.75);

\begin{scope}
  \fill[TUMBlue2!45] (1.5, 1.8) rectangle (3.1, 2.7);
\end{scope}
\draw[TUMBlue1!60, thick, rounded corners=2pt]
  (1.5, 1.8) rectangle (3.1, 2.7);

\begin{scope}
  \fill[TUMBlue2!45] (10.5, 1.8) rectangle (12.1, 2.7);
\end{scope}
\draw[TUMBlue1!60, thick, rounded corners=2pt]
  (10.5, 1.8) rectangle (12.1, 2.7);

\begin{scope}
  \fill[TUMGreen!30] (2.5, 0.3) rectangle (4.1, 1.2);
\end{scope}
\draw[TUMGreen!55, thick, rounded corners=2pt]
  (2.5, 0.3) rectangle (4.1, 1.2);
\node[annotation, text=TUMGreen!70!black, font=\small, align=center] at (1.6, 0.755) {Tracked\\vehicle};

\begin{scope}
  \fill[TUMGreen!55] (9.9, 0.3) rectangle (11.5, 1.2);
\end{scope}
\draw[TUMGreen!75, thick, rounded corners=2pt]
  (9.9, 0.3) rectangle (11.5, 1.2);
\node[annotation, text=TUMGreen!70!black, font=\small, align=center] at (12.4, 0.755) {Detected\\vehicle};

\begin{scope}[on background layer]
  \fill[TUMBlue1!35] (6.1, 1.8) rectangle (7.9, 2.7);
\end{scope}
\draw[TUMBlue1!90, very thick, rounded corners=3pt]
  (6.1, 1.8) rectangle (7.9, 2.7);
\node[annotation, text=TUMBlue1, font=\small\bfseries] at (7.0, 2.25) {Ego};


\draw[TUMGreen!60!black, thick, dashed] (6.5, 0.0) rectangle (11, 1.5);

\draw[TUMGreen!50!black, thin] (6.5,  0.75) -- (6.5,  -0.5);
\draw[TUMGreen!50!black, thin] (11, 0.75) -- (11, -0.5);
\draw[{Stealth[length=4pt,width=3pt]}-{Stealth[length=4pt,width=3pt]}, TUMGreen!60!black, thick]
  (6.5, -0.4) -- (11, -0.4);
\node[annotation, text=TUMGreen!60!black, font=\small, below] at (8.75, -0.4) {$d_\mathrm{search}$};
\fill[TUMBlue1!80]  (6.5, 2.25) circle (2pt);

\draw[red!60, thick, dashed] (3.6, 0.0) -- (3.6, 1.5);

\draw[gray!45, thin] (3.6, 0.0) -- (3.6, -0.5);
\draw[gray!45, thin] (6.5, 1.5) -- (6.5, -0.5);
\draw[dim] (3.6, -0.4) -- (6.5, -0.4);
\node[annotation, text=gray!50!black, font=\small, below] at (5.05, -0.4) {$d_\mathrm{pass}$};

\draw[TUMOrange!60, thin, dotted] (6.5, 2.25) -- (6.5, 0.0);

\fill[TUMGreen!70!black] (3.3, 0.75) circle (2pt);
\draw[gray!60!black, thin, dotted] (3.3, 0.75) -- (3.3, 3.5);
\draw[gray!60!black, thin, dotted] (6.5, 2.25) -- (6.5, 3.5);
\draw[dim] (3.3, 3.4) -- (6.5, 3.4);
\node[annotation, text=gray!50!black, above, font=\small] at (4.9, 3.4) {$-\Delta s_T$};

\fill[TUMGreen!70!black] (10.7, 0.75) circle (2pt);
\draw[gray!60!black, thin, dotted] (10.7, 0.75) -- (10.7, 3.5);
\draw[gray!60!black, thin, dotted] (6.5, 2.25) -- (6.5, 3.56);
\draw[dim] (6.5, 3.4) -- (10.7, 3.4);
\node[annotation, text=gray!50!black, above, font=\small] at (8.6, 3.4) {$\Delta s_{\mathrm{next}}$};

\draw[-{Stealth[length=6pt, width=5pt]}, TUMBlue1, very thick]
  (11.0, 3.4) -- (13.5, 3.4);
\node[annotation, text=TUMBlue1, font=\small, anchor=north] at (12, 3.9) {Travel direction};

\end{tikzpicture}
    \caption{Target tracking and handover in \acrshort{mobilp} (not to scale). Signed distances $\Delta s_T$ and $\Delta s_{\mathrm{next}}$ are measured from ego's rear axle to the centers of the tracked target and handover candidate, respectively, and are positive ahead. The simulation uses return and search thresholds $d_{\mathrm{pass}}=\SI{20}{\meter}$ and $d_{\mathrm{search}}=\SI{80}{\meter}$, respectively.}
    \label{fig:target-tracking}
\end{figure}

\emph{Target handover:} The nearest vehicle ahead in the adjacent right lane becomes the active target if it is within $d_{\mathrm{search}}$ and the remaining route length permits continuing the maneuver, irrespective of its speed (Fig.~\ref{fig:target-tracking}). This suppresses an intermediate return. If the new target is not slower than ego, the pass stalls and the timeout below applies.

\emph{Recovery when a pass stalls:} A passing timer starts when the left lane change is complete and restarts with each new target. Once it reaches $T_{\mathrm{pass}}$ while the target is still ahead, the policy requests a return regardless of the incentive and clearance conditions. This timeout addresses an ongoing pass and is distinct from the request recovery of Section~\ref{sec:module}.

In summary, \acrshort{mobilp} requests a lane change to the right if
\begin{equation}
\begin{split}
& \bigl(\chi \wedge I_{\mathrm{R}} \wedge [\Delta s_T < -d_{\mathrm{pass}} \vee \lambda_T]\bigr)\\
& \vee \bigl(\tau \geq T_{\mathrm{pass}} \wedge \Delta s_T > 0\bigr),
\end{split}
\label{eq:mobilp_return}
\end{equation}
where $\chi$ indicates that the holding period has elapsed, $I_{\mathrm{R}}$ that the filtered criteria in Eqs.~\eqref{eq:mobil_safety} and~\eqref{eq:mobil_right} hold, $\lambda_T$ that the target is lost or has left its lane sequence, and $\tau$ is the passing timer.

\section{Experimental Design}
\label{sec:setup}
The evaluation examines passing continuity under a temporary loss of the speed advantage, recovery from a stalled pass, and passing in surrounding traffic. All policies use the shared integration and downstream planner.

\subsection{Simulation Setup and Protocol}
The experiments use the Autoware Universe~0.51.0 planning simulation on a four-lane one-way highway with a speed limit of \SI{120}{\kilo\meter/\hour}, which also limits ego unless Table~\ref{tab:scenario_families} states otherwise. Other vehicles maintain preset speeds without reacting to the ego vehicle or changing lanes. The scenario time begins as soon as the ego vehicle has maintained its initial speed for \SI{3}{\second}. The other vehicles are then generated within a detection range of approximately \SI{300}{\meter}. The runs last \SI{180}{\second}, regardless of whether they are completed, with state records and event logs recorded at \SI{10}{\hertz}. Real-time execution results in temporal fluctuations, so repetitions of a configuration may differ from one another.

The module evaluates its policy at \SI{10}{\hertz}. Table~\ref{tab:params} summarizes the policy parameters. They were set from preliminary runs, fixed before the campaign together with the planner's safety settings, and not tuned for individual families or policies. The \acrshort{idm} desired speed corresponds to ego's initial speed and is not updated when a scenario lowers ego's speed limit.

\begin{table}[t]
\centering
\caption{Principal evaluated settings. Speeds are in km/h, distances in m, times in s, and accelerations in m/s$^2$.}
\label{tab:params}
\footnotesize
\setlength{\tabcolsep}{3pt}
\begin{tabular}{@{}llr@{}}
\toprule
Component & Parameter & Value \\
\midrule
\multirow{2}{*}{Module} & $d_{\mathrm{default}}$, $b_{\mathrm{risk}}$ & 1000, 1.2 \\
 & request timeout / cooldown & 25 / 3 \\
\addlinespace[2pt]
\multirow{3}{*}{\acrshort{fsm}} & approach range / headway & 150 / 10 \\
 & overtake / follower headway & 4 / 0.8 \\
 & state / passing dwell time & 0.2 / 5 \\
\addlinespace[2pt]
\multirow{2}{*}{\acrshort{idm}} & $a$, $b$, $T$, $s_0$, $\delta$ & 1.5, 2, 1, 3, 4 \\
 & desired speed ego / others & 100 or 120 / 120 \\
\addlinespace[2pt]
\multirow{2}{*}{\acrshort{mobil}} & $p$, $\Delta a_{\mathrm{th}}$, $\Delta a_{\mathrm{bias}}$, $b_{\mathrm{safe}}$ & 0.5, 0.08, 0.14, 3 \\
 & consecutive approval cycles & 7 \\
\addlinespace[2pt]
\multirow{3}{*}{\acrshort{mobilp}} & $d_{\mathrm{pass}}$ / $d_{\mathrm{search}}$ & 20 / 80 \\
 & passing timeout / holding period & 30 / 5 \\
 & speed-deficit margin & $\approx 10$ \\
\bottomrule
\end{tabular}
\end{table}

\subsection{Scenario Families}
The scenario families cover the three evaluation aspects with situations that occur repeatedly on multi-lane highways. A target that speeds up temporarily or permanently, for example when a truck leaves an uphill section or a driver reacts to being overtaken, tests continuity and recovery. Fast vehicles approaching from behind, slower vehicles in the passing lane, and successive slow vehicles are the typical constraints of passing in traffic. Scenarios that share a base situation and vary its settings form a \emph{scenario family}, and each setting is a \emph{configuration}. The comparison comprises \textbf{174 runs across 42 configurations} in the eleven scenario families of Table~\ref{tab:scenario_families}, whose labels we use throughout. Each configuration is evaluated with all three policies after a full reset. Pulse-120 and Stall-120 have three repetitions per policy, all other configurations one.

Unless stated otherwise in Table~\ref{tab:scenario_families}, ego starts at \SI{120}{\kilo\meter/\hour} and approaches a target \SI{140}{\meter} ahead at \SI{90}{\kilo\meter/\hour} in the original lane. In the continuity and recovery families, a scripted change of the target speed or of ego's speed limit is applied after the first completed left lane change while the target is still ahead. One Stall-100 setting additionally waits until the gap falls below \SI{40}{\meter}. We call this change the disturbance. Its rules are identical across policies, while the resulting moment and traffic state depend on each policy's preceding maneuver. The traffic families involve no disturbance except Slow-pass.

\begin{table}[t]
\centering
\caption{Scenario families with $n$ configurations and $N$ runs. Speeds in km/h, distances in m from ego's rear axle to actor centers.}
\label{tab:scenario_families}
\footnotesize
\setlength{\tabcolsep}{3pt}
\begin{tabular}{@{}lp{0.50\columnwidth}rr@{}}
\toprule
Label & Scenario and varied setting & $n$ & $N$ \\
\midrule
\multicolumn{4}{c}{\textit{Continuity}} \\
Pulse-120 & Target accelerates to 120 for 5, 8, 12, 16, or 20 s & 5 & 45 \\
Pulse-110/130 & Target accelerates to 110 for 12 s, or to 130 for 8 or 12 s & 3 & 9 \\
\midrule
\multicolumn{4}{c}{\textit{Recovery}} \\
Recovery & Target accelerates to 120, 125, or 130 and keeps that speed & 3 & 9 \\
Stall-120 & Ego capped at 90 with the target 140 or 150~m ahead, or target accelerates to 120 with the target 150~m ahead & 3 & 27 \\
Stall-100 & Ego limit and initial speed 100, target 100~m ahead at 80. Ego capped at 80 after the first left lane change, at once or when the gap falls below 40~m, or target accelerates to 100 & 3 & 9 \\
\midrule
\multicolumn{4}{c}{\textit{Surrounding traffic}} \\
Target-speed & Target speed 80, 90, 100, 105, or 110 & 5 & 15 \\
Slow-pass & Target accelerates to 100 or 110 and keeps that speed & 2 & 6 \\
Follower & Vehicle at 130 in the passing lane 180, 140, 100, 70, or 40~m behind & 5 & 15 \\
Successive & Two targets at 90, the first 120~m ahead, with center spacing 25, 50, 80, 120, or 160~m & 5 & 15 \\
Lane-leader & Vehicle in the passing lane 180~m ahead at 80, 85, 90, 95, or 100 & 5 & 15 \\
No-target & No vehicle ahead, or a vehicle ahead at 120 or 130 & 3 & 9 \\
\midrule
Total & & 42 & 174 \\
\bottomrule
\end{tabular}
\end{table}

Twelve planner probes with the decision policy disabled isolate return feasibility. Starting in the passing lane with an equal-speed target ahead in the original lane, manual return requests at 80, 90, and \SI{120}{\kilo\meter/\hour} and gaps of 40 to \SI{180}{\meter} show when the planner can execute a return.

\subsection{Evaluation Measures}
We report completion time $t_C$, time outside the original lane $t_A$, mean positive speed deficit below ego's current speed limit $\Delta v$, and executed lane changes $N_{\mathrm{LC}}$. Completion requires a return to the original lane with bumper clearance, ahead of the targets for passing and behind the target for recovery, sustained for \SI{2}{\second}. For passing, $t_C$ counts from scenario start, for recovery from the disturbance. Mean completion times are averaged over the completed runs of a family, whereas the other metrics include every run. In three runs of the Lane-leader family, the passed vehicle left the simulator's \SI{300}{\meter} ground-truth range before completion and was extrapolated at constant speed.

\section{Results and Discussion}
\label{sec:results}
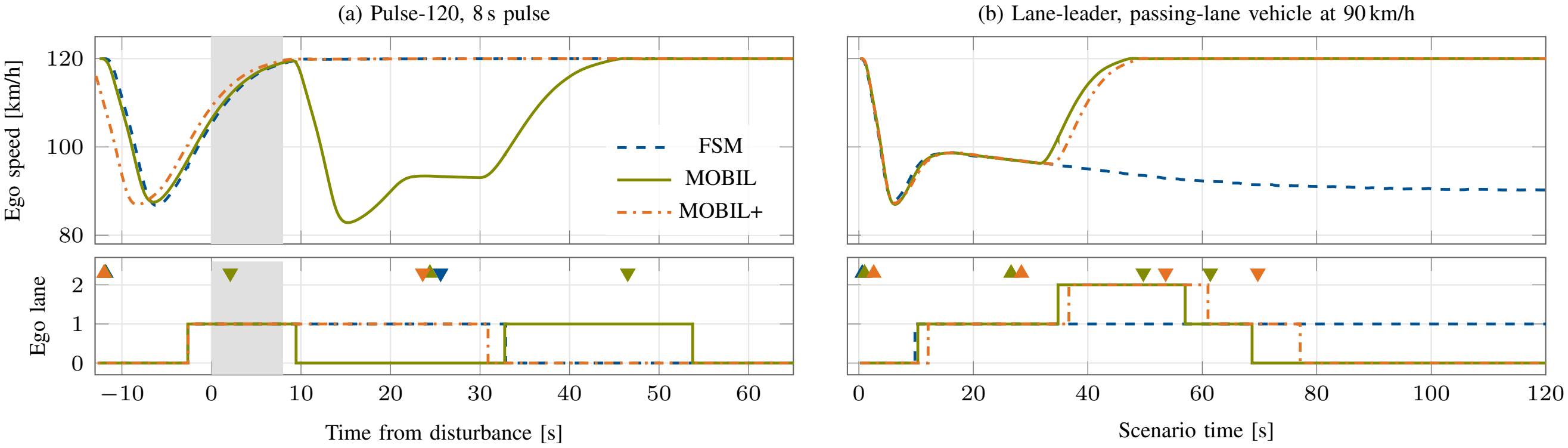
\begin{figure*}[t]
\centering

\definecolor{TUMBlue2}{HTML}{005293}
\definecolor{TUMGreen}{HTML}{A2AD00}
\definecolor{TUMOrange}{HTML}{E37222}

\begin{tikzpicture}
\begin{groupplot}[
  group style={group size=2 by 2, horizontal sep=0.6cm, vertical sep=0.15cm,
               x descriptions at=edge bottom, y descriptions at=edge left},
  scale only axis, width=7.75cm,
  xlabel near ticks, ylabel near ticks,
  tick label style={font=\scriptsize}, label style={font=\scriptsize},
  title style={font=\scriptsize, yshift=-6pt},
  grid=major, grid style={black!10}, axis line style={black!60}, tick style={black!60},
  every axis plot/.append style={line width=0.9pt},
  fsm/.style={TUMBlue2, dashed},
  mobil/.style={TUMGreen!80!black, solid},
  hybrid/.style={TUMOrange, dash dot},
  reqL/.style={only marks, mark=triangle*, mark size=2pt, forget plot},
  reqR/.style={only marks, mark=triangle*, mark size=2pt, mark options={rotate=180}, forget plot},
  pulse/.style={fill=black!12, draw=none, forget plot},
  legend style={font=\scriptsize, draw=none, fill=white, fill opacity=0.85, text opacity=1,
                legend columns=1, at={(0.98,0.04)}, anchor=south east,
                /tikz/every even column/.append style={column sep=0.25cm}},
]
\nextgroupplot[height=2.3cm, xmin=-13, xmax=65, ymin=78, ymax=125, ytick={80,100,120},
               ylabel={Ego speed [km/h]}, title={(a) Pulse-120, \SI{8}{\second} pulse}]
\addplot[pulse] coordinates {(0,78) (8,78) (8,125) (0,125)} \closedcycle;
\addplot[fsm]    table[x=t, y=v] {figures/data/sim_H02_fsm.dat};
\addplot[mobil]  table[x=t, y=v] {figures/data/sim_H02_mobil.dat};
\addplot[hybrid] table[x=t, y=v] {figures/data/sim_H02_hybrid.dat};
\legend{FSM, MOBIL, MOBIL+}
\nextgroupplot[height=2.3cm, xmin=-2, xmax=120, ymin=78, ymax=125, ytick={80,100,120},
               title={(b) Lane-leader, passing-lane vehicle at \SI{90}{\kilo\meter/\hour}}]
\addplot[fsm]    table[x=t, y=v] {figures/data/sim_E03_fsm.dat};
\addplot[mobil]  table[x=t, y=v] {figures/data/sim_E03_mobil.dat};
\addplot[hybrid] table[x=t, y=v] {figures/data/sim_E03_hybrid.dat};
\nextgroupplot[height=1.3cm, xmin=-13, xmax=65, ymin=-0.3, ymax=2.7, ytick={0,1,2},
               ylabel={Ego lane}, xlabel={Time from disturbance [s]}]
\addplot[pulse] coordinates {(0,-0.3) (8,-0.3) (8,2.6) (0,2.6)} \closedcycle;
\addplot[fsm, const plot]    table[x=t, y=lane] {figures/data/sim_H02_fsm.dat};
\addplot[mobil, const plot]  table[x=t, y=lane] {figures/data/sim_H02_mobil.dat};
\addplot[hybrid, const plot] table[x=t, y=lane] {figures/data/sim_H02_hybrid.dat};
\addplot[reqL, TUMBlue2]          coordinates {(-11.8,2.3)};
\addplot[reqR, TUMBlue2]          coordinates {(25.6,2.3)};
\addplot[reqL, TUMGreen!80!black] coordinates {(-11.9,2.3) (24.4,2.3)};
\addplot[reqR, TUMGreen!80!black] coordinates {(2.1,2.3) (46.5,2.3)};
\addplot[reqL, TUMOrange]         coordinates {(-12.0,2.3)};
\addplot[reqR, TUMOrange]         coordinates {(23.6,2.3)};
\nextgroupplot[height=1.3cm, xmin=-2, xmax=120, ymin=-0.3, ymax=2.7, ytick={0,1,2},
               xlabel={Scenario time [s]}]
\addplot[fsm, const plot]    table[x=t, y=lane] {figures/data/sim_E03_fsm.dat};
\addplot[mobil, const plot]  table[x=t, y=lane] {figures/data/sim_E03_mobil.dat};
\addplot[hybrid, const plot] table[x=t, y=lane] {figures/data/sim_E03_hybrid.dat};
\addplot[reqL, TUMBlue2]          coordinates {(0.6,2.3)};
\addplot[reqL, TUMGreen!80!black] coordinates {(1.0,2.3) (26.6,2.3)};
\addplot[reqR, TUMGreen!80!black] coordinates {(49.7,2.3) (61.4,2.3)};
\addplot[reqL, TUMOrange]         coordinates {(2.6,2.3) (28.4,2.3)};
\addplot[reqR, TUMOrange]         coordinates {(53.6,2.3) (69.7,2.3)};
\end{groupplot}
\end{tikzpicture}
\vspace{-6pt}
\caption{First-repetition traces of ego speed and lane (0 is the original lane). (a) Pulse-120 with an \SI{8}{\second} pulse (shaded), aligned to the disturbance. \acrshort{mobil} returns and starts a second pass, \acrshort{mobilp} keeps the pass. (b) Lane-leader with the passing-lane vehicle at \SI{90}{\kilo\meter/\hour}. \acrshort{fsm} remains behind it, \acrshort{mobil} and \acrshort{mobilp} pass via a third lane. Triangles mark lane-change requests, up for left and down for right.}
\label{fig:simulation_diagnostics}
\end{figure*}
\begin{table*}[t]
\centering
\caption{Results per family and policy. $C$ completed out of all runs, and means of completion time $t_C$ (completed runs only), time outside the original lane $t_A$, speed deficit $\Delta v$, and lane changes $N_{\mathrm{LC}}$. Times in s, speeds in km/h. Italics mark the highest completion and the lowest metric values among policies that complete every run. Pulse-110/130, No-target, and Stall-100 are described in the text.}
\label{tab:simulation_results}
\footnotesize
\setlength{\tabcolsep}{3pt}
\begin{minipage}[t]{0.49\textwidth}
\vspace{0pt}
\centering
\begin{tabular*}{\linewidth}{@{\extracolsep{\fill}}lrrrrr@{}}
\toprule
Policy & $C$ & $t_C$ & $t_A$ & $\Delta v$ & $N_{\mathrm{LC}}$ \\
\midrule
\multicolumn{6}{c}{\textit{Pulse-120}} \\
\acrshort{fsm} & \textit{15/15} & 49.6 & 39.6 & \textit{1.68} & \textit{2.00} \\
\acrshort{mobil} & \textit{15/15} & 62.0 & \textit{33.7} & 4.27 & 3.87 \\
\acrshort{mobilp} & \textit{15/15} & \textit{48.8} & 36.9 & 1.82 & \textit{2.00} \\
\addlinespace[3pt]
\multicolumn{6}{c}{\textit{Recovery}} \\
\acrshort{fsm} & 0/3 & -- & 169.9 & 1.69 & 1.00 \\
\acrshort{mobil} & \textit{3/3} & \textit{9.3} & \textit{12.0} & \textit{1.69} & \textit{2.00} \\
\acrshort{mobilp} & \textit{3/3} & 38.6 & 41.2 & 1.82 & \textit{2.00} \\
\addlinespace[3pt]
\multicolumn{6}{c}{\textit{Stall-120}} \\
\acrshort{fsm} & 0/9 & -- & 157.0 & 3.32 & 1.00 \\
\acrshort{mobil} & \textit{9/9} & \textit{11.7} & \textit{14.3} & \textit{1.54} & \textit{2.00} \\
\acrshort{mobilp} & 6/9 & 39.1 & 83.8 & 1.70 & 1.67 \\
\addlinespace[3pt]
\multicolumn{6}{c}{\textit{Slow-pass}} \\
\acrshort{fsm} & \textit{2/2} & 59.1 & 49.0 & \textit{1.68} & \textit{2.00} \\
\acrshort{mobil} & \textit{2/2} & \textit{51.5} & 41.4 & 1.70 & \textit{2.00} \\
\acrshort{mobilp} & \textit{2/2} & 51.9 & \textit{39.9} & 1.83 & \textit{2.00} \\
\bottomrule
\end{tabular*}
\end{minipage}\hfill
\begin{minipage}[t]{0.49\textwidth}
\vspace{0pt}
\centering
\begin{tabular*}{\linewidth}{@{\extracolsep{\fill}}lrrrrr@{}}
\toprule
Policy & $C$ & $t_C$ & $t_A$ & $\Delta v$ & $N_{\mathrm{LC}}$ \\
\midrule
\multicolumn{6}{c}{\textit{Target-speed}} \\
\acrshort{fsm} & \textit{5/5} & 50.8 & 37.8 & 1.35 & \textit{2.00} \\
\acrshort{mobil} & \textit{5/5} & \textit{43.6} & \textit{33.9} & \textit{1.20} & \textit{2.00} \\
\acrshort{mobilp} & 4/5 & 45.0 & 30.4 & 2.80 & 1.80 \\
\addlinespace[3pt]
\multicolumn{6}{c}{\textit{Follower}} \\
\acrshort{fsm} & \textit{5/5} & \textit{42.6} & 25.4 & \textit{2.57} & \textit{2.00} \\
\acrshort{mobil} & \textit{5/5} & 42.7 & \textit{22.1} & 3.06 & \textit{2.00} \\
\acrshort{mobilp} & \textit{5/5} & 50.4 & 23.6 & 4.00 & \textit{2.00} \\
\addlinespace[3pt]
\multicolumn{6}{c}{\textit{Successive}} \\
\acrshort{fsm} & \textit{5/5} & \textit{41.6} & \textit{31.8} & \textit{1.91} & \textit{2.00} \\
\acrshort{mobil} & \textit{5/5} & 44.2 & 33.7 & 1.97 & \textit{2.00} \\
\acrshort{mobilp} & \textit{5/5} & 47.3 & 35.0 & 2.14 & \textit{2.00} \\
\addlinespace[3pt]
\multicolumn{6}{c}{\textit{Lane-leader}} \\
\acrshort{fsm} & 3/5 & 58.5 & 89.6 & 15.59 & 1.60 \\
\acrshort{mobil} & \textit{5/5} & \textit{86.3} & 50.7 & \textit{7.66} & 3.60 \\
\acrshort{mobilp} & \textit{5/5} & 94.4 & \textit{50.1} & 8.03 & \textit{3.20} \\
\bottomrule
\end{tabular*}
\end{minipage}
\end{table*}

Table~\ref{tab:simulation_results} reports completion, efficiency, and lane-change counts. \acrshort{fsm} preserves passing continuity, while \acrshort{mobil} supports additional passing lanes and earlier recovery. \acrshort{mobilp} combines continuity with additional passing lanes, but its later recovery depends on downstream execution feasibility.

\subsection{Continuity during Temporary Acceleration}
In Pulse-120, \acrshort{mobilp} and \acrshort{fsm} complete every pass with one left and one right lane change. \acrshort{mobil} returns behind the target and starts a second pass in 14 of 15 runs (Fig.~\ref{fig:simulation_diagnostics}a). Keeping the pass reduces the mean completion time by 21\% relative to \acrshort{mobil} and avoids the additional lane changes. \acrshort{fsm} reaches a similar completion time with a slightly smaller speed deficit. Persistence costs about \SI{3}{\second} more in the passing lane than \acrshort{mobil}'s early return.

\acrshort{mobilp} finishes earlier than \acrshort{mobil} in all twelve matched repetitions with pulses of 8 to \SI{20}{\second}. The \SI{5}{\second} pulse is mixed. Pulse-110/130, which all policies complete, confirms that the benefit depends on losing the passing advantage. At \SI{130}{\kilo\meter/\hour} continuity pays off, whereas at \SI{110}{\kilo\meter/\hour} \acrshort{mobil} passes continuously and finishes slightly earlier.

\subsection{Recovery and Execution Feasibility}
In Recovery, \acrshort{mobil} and \acrshort{mobilp} return behind the target. \acrshort{fsm} remains in the passing lane because its transition graph provides no stalled-pass return. \acrshort{mobil} acts on its incentive criterion and returns after \SI{9}{\second} on average. \acrshort{mobilp} waits for its \SI{30}{\second} passing timeout and needs \SI{39}{\second}.

In Stall-120, this delay can forfeit an executable return. With ego capped at \SI{90}{\kilo\meter/\hour} and the target initially \SI{140}{\meter} ahead, all three \acrshort{mobilp} requests remain unexecuted, whereas \acrshort{mobil} returns earlier. The other two configurations permit the later return. The planner probes connect this to gap-dependent feasibility. Among the tested settings, a return requires at least \SI{100}{\meter} at 80 and \SI{90}{\kilo\meter/\hour} and \SI{120}{\meter} at \SI{120}{\kilo\meter/\hour}. Failed probes report overlap of the planner's extended safety polygons. In the first failed Stall-120 run, the gap settles near \SI{94}{\meter} and thus below the smallest executable probe gap at that speed. In Stall-100, no policy returns. \acrshort{mobil}'s filtered criterion never favors a return, and \acrshort{mobilp}'s three timeout requests remain unexecuted.

\begin{figure*}[t]
    \centering
    \begin{minipage}[t]{0.242\textwidth}
        \centering
        \fbox{\includegraphics[width=\dimexpr\linewidth-2\fboxsep-2\fboxrule\relax]{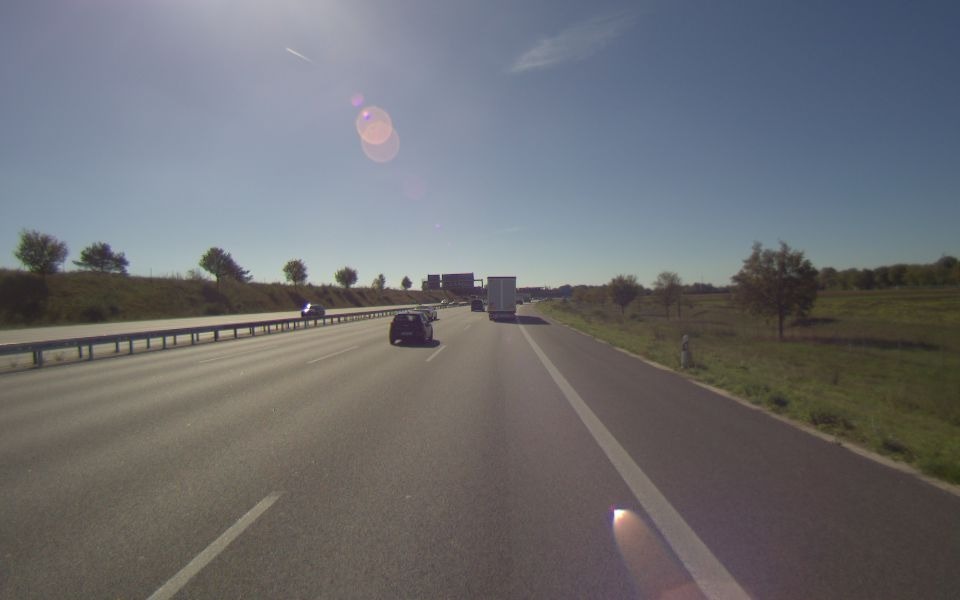}}\\[-1pt]
        {\scriptsize\textbf{(a)} Left request, $t=0$\,s}
    \end{minipage}\hfill
    \begin{minipage}[t]{0.242\textwidth}
        \centering
        \fbox{\includegraphics[width=\dimexpr\linewidth-2\fboxsep-2\fboxrule\relax]{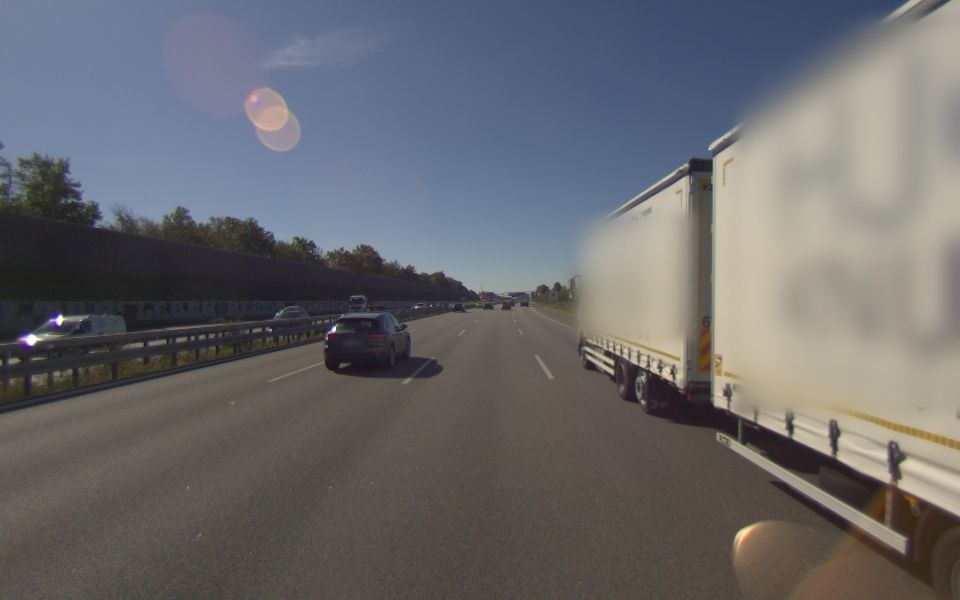}}\\[-1pt]
        {\scriptsize\textbf{(b)} Passing the target, $t=33$\,s}
    \end{minipage}\hfill
    \begin{minipage}[t]{0.242\textwidth}
        \centering
        \fbox{\includegraphics[width=\dimexpr\linewidth-2\fboxsep-2\fboxrule\relax]{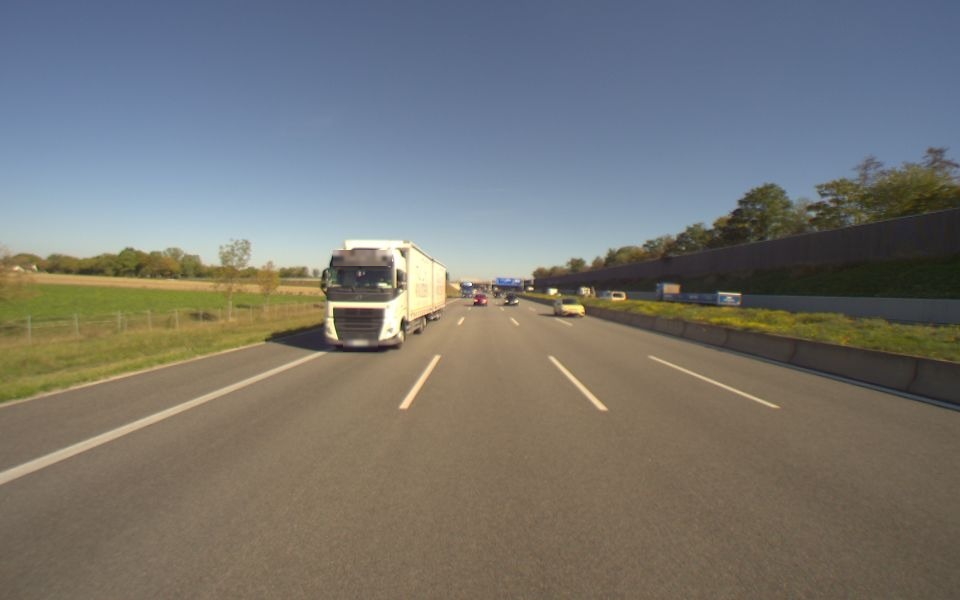}}\\[-1pt]
        {\scriptsize\textbf{(c)} Rear view at return request, $t=42$\,s}
    \end{minipage}\hfill
    \begin{minipage}[t]{0.242\textwidth}
        \centering
        \fbox{\includegraphics[width=\dimexpr\linewidth-2\fboxsep-2\fboxrule\relax]{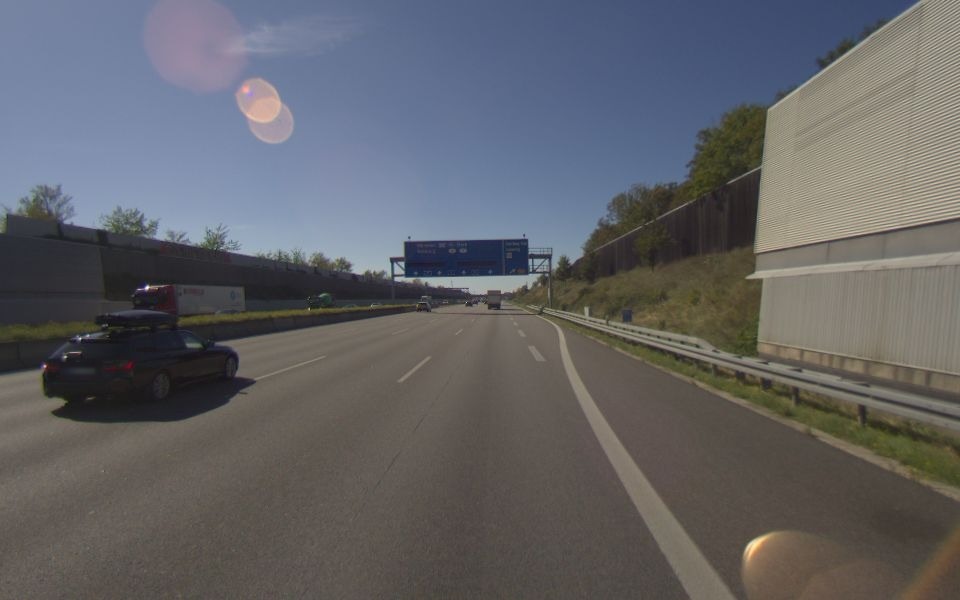}}\\[-1pt]
        {\scriptsize\textbf{(d)} Return completed, $t=56$\,s}
    \end{minipage}

    \vspace{4pt}

\definecolor{TUMBlue1}{HTML}{003359}
\definecolor{TUMBlue2}{HTML}{005293}
\definecolor{TUMGreen}{HTML}{A2AD00}
\definecolor{TUMOrange}{HTML}{E37222}

\providecommand{\edgarcarS}[3]{%
  \begin{scope}[shift={(#1,#2)}, scale=0.72, transparency group, opacity=#3]
    \fill[TUMBlue1!35, rounded corners=3pt] (-0.8,-0.45) rectangle (0.8,0.45);
    \fill[TUMBlue1!12, rounded corners=2pt] (-0.62,-0.33) rectangle (0.22,0.33);
    \fill[TUMBlue1!75, rounded corners=1pt] (0.36,-0.34) -- (0.62,-0.27) -- (0.62,0.27) -- (0.36,0.34) -- cycle;
    \fill[TUMBlue1!75] (-0.72,-0.27) rectangle (-0.65,0.27);
    \filldraw[fill=white, draw=TUMBlue1, line width=0.4pt] (-0.2,0) circle (0.13);
    \draw[TUMBlue1!90, very thick, rounded corners=3pt] (-0.8,-0.45) rectangle (0.8,0.45);
  \end{scope}}

\begin{tikzpicture}[
  x=1cm,y=0.85cm,
  centerline/.style={dashed, gray, thick, -{Stealth[length=3pt]}},
  annotation/.style={font=\scriptsize},
  leader/.style={gray!60!black, thin, dotted},
  dim/.style={{Stealth[length=4pt, width=3pt]}-{Stealth[length=4pt, width=3pt]}, thick, gray!50!black},
]
\def\xT{7.60}  \def\xA{2.45}  \def\xB{7.74}  \def\xC{9.82}  \def\xD{14.80}

\begin{scope}[on background layer]
  \fill[TUMBlue2!33] (0.3, 1.0) rectangle (16.0, 2.0);
  \fill[TUMBlue2!15] (0.3, 0.0) rectangle (16.0, 1.0);
\end{scope}
\draw[thick, TUMBlue1!80] (0.3, 2.0) -- (16.0, 2.0);
\draw[thick, TUMBlue1!80] (0.3, 0.0) -- (16.0, 0.0);
\draw[thick, TUMBlue1!50, dashed] (0.3, 1.0) -- (16.0, 1.0);
\draw[thick, gray] (0.3, 0.0) -- (0.3, 2.0);
\draw[thick, gray] (16.0, 0.0) -- (16.0, 2.0);
\draw[centerline] (0.3, 1.5) -- (16.0, 1.5);
\draw[centerline] (0.3, 0.5) -- (16.0, 0.5);
\node[annotation, text=gray!60!black, anchor=west, inner sep=1pt] at (0.38, 1.83) {passing lane};
\node[annotation, text=gray!60!black, anchor=west, inner sep=1pt] at (0.38, 0.83) {original lane};

\draw[TUMOrange, very thick, -{Stealth[length=5pt, width=4pt]}]
  (\xA+0.75, 0.5) .. controls (\xA+1.6, 0.5) and (\xA+1.6, 1.5) .. (\xA+2.5, 1.5);
\draw[TUMOrange, very thick, -{Stealth[length=5pt, width=4pt]}]
  (\xD-2.6, 1.5) .. controls (\xD-1.75, 1.5) and (\xD-1.75, 0.5) .. (\xD-0.9, 0.5);

\fill[TUMGreen!30, rounded corners=2pt] (\xT-0.6, 0.17) rectangle (\xT+0.6, 0.83);
\draw[TUMGreen!55, thick, rounded corners=2pt] (\xT-0.6, 0.17) rectangle (\xT+0.6, 0.83);
\node[annotation, text=TUMGreen!70!black, align=center, inner sep=0pt] at (\xT, 0.5) {Target\\\SI{84}{\kilo\meter/\hour}};

\edgarcarS{\xA}{0.5}{0.45}
\edgarcarS{\xB}{1.5}{0.65}
\edgarcarS{\xC}{1.5}{0.85}
\edgarcarS{\xD}{0.5}{1.0}

\node[annotation, text=TUMBlue1, anchor=south, inner sep=1pt] at (\xA, 1.07) {\textbf{(a)} \SI{84}{\kilo\meter/\hour}};
\node[annotation, text=TUMBlue1, anchor=south, inner sep=1pt] at (\xB, 2.05) {\textbf{(b)} \SI{102}{\kilo\meter/\hour}};
\node[annotation, text=TUMBlue1, anchor=south, inner sep=1pt] at (\xC, 2.05) {\textbf{(c)} \SI{103}{\kilo\meter/\hour}};
\node[annotation, text=TUMBlue1, anchor=south, inner sep=1pt] at (\xD, 1.07) {\textbf{(d)} \SI{94}{\kilo\meter/\hour}};

\draw[leader] (\xA, 0.17) -- (\xA, -0.55);
\draw[leader] (\xT, 0.17) -- (\xT, -0.55);
\draw[leader] (\xC, 1.17) -- (\xC, -0.55);
\draw[dim] (\xA, -0.45) -- (\xT, -0.45);
\draw[dim] (\xT, -0.45) -- (\xC, -0.45);
\node[annotation, text=gray!50!black, below] at ({(\xA+\xT)/2}, -0.5) {$\Delta s_T=\SI{+51}{\meter}$};
\node[annotation, text=gray!50!black, below] at ({(\xT+\xC)/2}, -0.5) {$\Delta s_T=\SI{-22}{\meter}<-d_{\mathrm{pass}}$};

\draw[-{Stealth[length=6pt, width=5pt]}, TUMBlue1, very thick] (14.0, -0.5) -- (16.0, -0.5);
\node[annotation, text=TUMBlue1, anchor=north] at (14.8, -0.08) {Travel direction};

\end{tikzpicture}
    \caption{On-road overtaking with the research vehicle on a public highway with four lanes per direction, using \acrshort{mobilp}. Top: front-camera frames at the left request (a), alongside the tracked target (b), and after the return (d); (c) rear-camera frame at the return request with the target about \SI{20}{\meter} behind. Bottom: schematic bird's-eye view in the target's frame with ego snapshots at the recorded longitudinal positions and ego speeds; $\Delta s_T$ is measured from the ego rear axle to the target center. The return request follows $\Delta s_T<-d_{\mathrm{pass}}$ within \SI{0.5}{\second}. Vehicle sizes and the lane-change arrows are schematic; position (d) is extrapolated from the ego speed after the target track was lost.}
    \label{fig:onroad_overtaking}
\end{figure*}
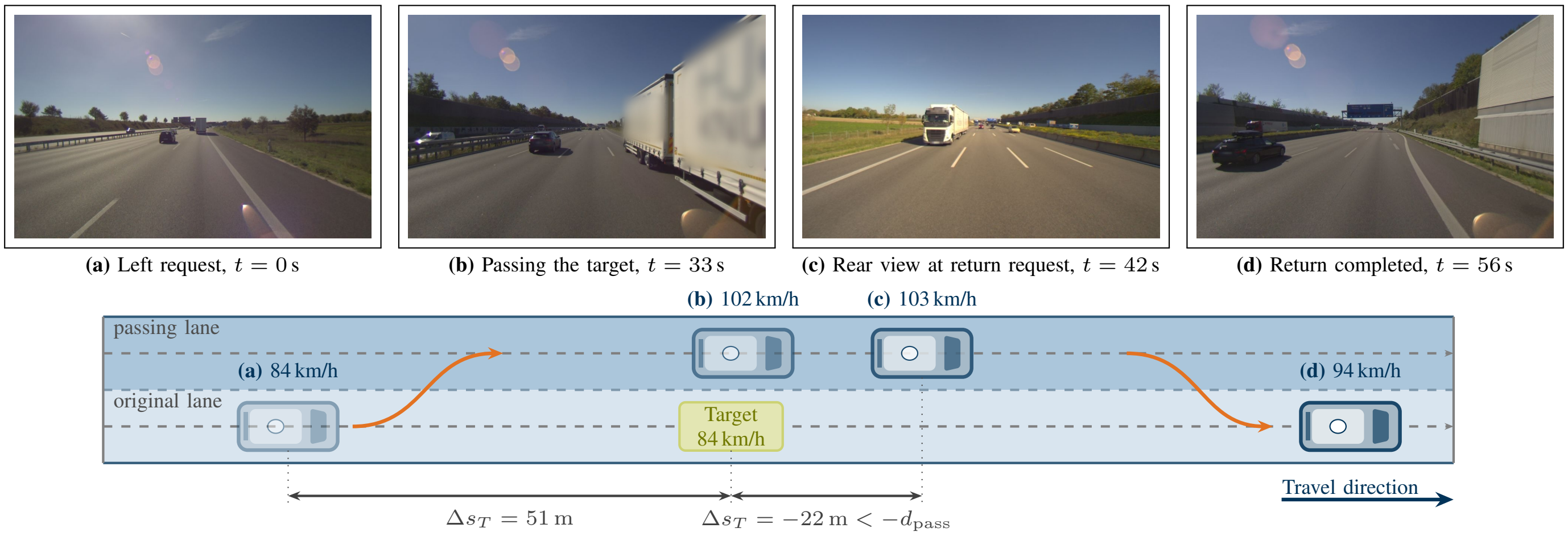

\subsection{Passing in Surrounding Traffic}
In No-target, all policies stay in the original lane without requests. All policies complete Follower, Successive, and Slow-pass. In Successive, \acrshort{mobilp} hands over its target in all five configurations, but every policy passes both vehicles with two lane changes. Handover therefore shows no efficiency benefit here.

In Target-speed, \acrshort{mobilp} does not finish against the \SI{110}{\kilo\meter/\hour} target, presumably because its speed-deficit gate delays the first left request until too little run time remains. Across the traffic families, \acrshort{mobilp}'s mean completion times exceed \acrshort{mobil}'s by up to \SI{8}{\second}. Likely causes are the delayed first request (speed-deficit gate) and a return that additionally waits for $d_{\mathrm{pass}}$ clearance and the holding period. The Target-speed means rest on different completion subsets. In Lane-leader, \acrshort{mobil} and \acrshort{mobilp} use a third lane in three settings and complete all five (Fig.~\ref{fig:simulation_diagnostics}b). \acrshort{fsm} remains behind the passing-lane vehicle in two settings, consistent with its single-pass transition graph.

Seven requests remain unexecuted in total: six \acrshort{mobilp} returns in the Stall families and one \acrshort{fsm} left request in Lane-leader, which \acrshort{fsm} repeats successfully after the request timeout. No footprint overlap or carriageway departure is recorded in any run.

\subsection{Implications and Limitations}
\label{sec:simulation_limits}
These results concern the configured policies, highway scenes with non-reactive actors, and the shared planner settings. The pulses are shorter than the tested \SI{30}{\second} passing timeout. Timeout sensitivity and the separate effect of the speed-deficit gate were not evaluated. The route-distance constraint is an integration feature whose boundary behavior is not evaluated here, and tests with successive targets do not establish a handover advantage. Three repetitions in selected configurations assess repeatability rather than population success rates. Recorded separation and overlap checks do not provide general safety guarantees.

\section{Real-World Deployment}
\label{sec:onroad}

\subsection{Deployment and Setup}
The \emph{Highway Overtaking Module} is deployed as a standalone node in the regular software stack of a research vehicle, an adapted Autoware Universe~0.51.0 stack as described in~\cite{seegert2026disengagement}, with \acrshort{mobilp} as the active decision policy. It has executed further overtaking maneuvers in test drives on public highways. Here we report one recorded drive in detail, on a public highway in Germany with four lanes in the direction of travel. The global route starts in urban surroundings, enters the highway via an on-ramp, and ends in urban surroundings. The recorded drive covers \SI{12.5}{\kilo\meter}, of which \SI{10.8}{\kilo\meter} were driven autonomously at up to \SI{105}{\kilo\meter/\hour} in free-flowing traffic under dry and sunny conditions. A safety driver supervised the drive and did not intervene during the maneuver reported below.

\subsection{Recorded Maneuver}
In the urban part of the route and during the mandatory merge from the on-ramp, the module issued no requests, as intended. On the highway, ego closed up on a truck in the rightmost through lane and followed it at \SI{84}{\kilo\meter/\hour}. At a distance of \SI{51}{\meter} to the target center, the module requested a left lane change ($t=0$ in Fig.~\ref{fig:onroad_overtaking}). Autoware's behavior path planner approved the request within \SI{0.2}{\second} and reported the lane change complete after \SI{15}{\second}. The lateral motion itself took about \SI{6}{\second} with a peak lateral acceleration below \SI{0.7}{\meter/\second\squared}. Ego then accelerated to \SI{105}{\kilo\meter/\hour} and passed the tracked target at $t=\SI{35}{\second}$. Once the target was \SI{20}{\meter} behind the ego rear axle ($\Delta s_T<-d_{\mathrm{pass}}$ at $t=\SI{41.6}{\second}$), the module requested the return \SI{0.5}{\second} later, consistent with Eq.~\eqref{eq:mobilp_return}. The planner approved the return immediately, and ego was back in the original lane at $t=\SI{56}{\second}$, \SI{1.4}{\kilo\meter} after the first request.

The same drive contained a second overtaking maneuver initiated by the module, in which the planner found no safe path for the first left request. The module restored the original route after the request timeout and re-requested after the cooldown, after which both lane changes were executed. This exercised the request-recovery mechanism of Section~\ref{sec:module} in real traffic.

This on-road test demonstrates execution of the integrated \emph{Highway Overtaking Module} with real sensing, planning, and control. It does not establish a general success rate, safety margin, or robustness across traffic conditions.

\section{Conclusion}
\label{sec:conclusion}
We introduced an open-source \emph{Highway Overtaking Module} that extends Autoware to include discretionary passing decisions while leaving path generation and safety checks to the native planner. In 174 simulation runs with 42 configurations, its maneuver-aware policy \acrshort{mobilp} combines the passing continuity of the \acrshort{fsm} baseline with the multi-lane passing of \acrshort{mobil} and, unlike the \acrshort{fsm}, returns from stalled passes. If the target vehicle temporarily accelerates, \acrshort{mobilp} keeps the pass and needs 21\% less time than \acrshort{mobil}. Its timeout-based recovery is slower than the incentive-based return of \acrshort{mobil} and can arrive after the planner is no longer able to execute it. The benefit of maneuver persistence therefore depends on the feasibility of the return. An autonomous overtaking maneuver on a public highway, reaching speeds above \SI{100}{\kilo\meter/\hour}, confirms the integration under real-world conditions. Future work should link maneuver persistence to the planner’s feasibility, for example by estimating executable return windows before the passing timeout expires, and evaluate the policies in reactive traffic.

\section*{Acknowledgment}
The authors used Claude (Anthropic) and ChatGPT (OpenAI) to assist with the implemented code, the code that renders the figures, and language editing in all sections. All ideas, methods, measurements, and conclusions are the authors’ own, and the authors take full responsibility for the content of this paper.

\bibliographystyle{IEEEtran}
\bibliography{literature}
\end{document}